\documentclass[11pt]{article}

\usepackage[margin=1in]{geometry}
\usepackage[utf8]{inputenc}
\usepackage[T1]{fontenc}
\usepackage{lmodern}
\usepackage{microtype}
\usepackage{amsmath,amssymb,amsthm}
\usepackage{booktabs}
\usepackage{multirow}
\usepackage{graphicx}
\graphicspath{{paper_figures/}}
\usepackage{xcolor}
\usepackage{enumitem}
\usepackage{natbib}
\usepackage[colorlinks=true,linkcolor=blue!55!black,citecolor=blue!55!black,urlcolor=blue!55!black]{hyperref}
\usepackage{listings}

\setlist[itemize]{leftmargin=1.5em, itemsep=2pt, topsep=3pt}
\setlist[enumerate]{leftmargin=1.5em, itemsep=2pt, topsep=3pt}

\newtheorem{proposition}{Proposition}
\newtheorem{theorem}{Theorem}
\newtheorem{corollary}{Corollary}
\newtheorem{lemma}{Lemma}

\newcommand{\Dstruct}{\Delta_{\mathrm{struct}}}
\newcommand{\Derosion}{\Delta_{\mathrm{erosion}}}
\newcommand{\Crw}{C_{\mathrm{rw}}}
\newcommand{\mpp}{m_{\mathrm{pp}}}
\newcommand{\Lmask}{L(s)}

\title{\textbf{When Does Evaluation-Policy Self-Rewriting Pay Off?}\\
Scheduling Dominance, Structural-Prior Erosion, and Guarded Code Adaptation}

\author{
  Hanrui Wang$^{1,2}$\\[3pt]
  {\small\parbox{0.94\textwidth}{\centering $^{1}$Key Laboratory of Deep Petroleum Intelligent Exploration and Development, Institute of Geology and Geophysics, Chinese Academy of Sciences, Beijing 100029, China}}\\[2pt]
  {\small\parbox{0.94\textwidth}{\centering $^{2}$College of Earth and Planetary Sciences, University of Chinese Academy of Sciences, Beijing 100049, China}}\\[2pt]
  \texttt{wanghanrui22@mails.ucas.ac.cn}
}
\date{}

\begin{document}
\maketitle

\begin{abstract}
Self-improving agent loops increasingly allow language models to rewrite not only candidate solutions, but also the evaluation policies that allocate scarce testing budgets across heterogeneous task regimes. Whether such evaluation-policy self-rewriting pays back its meta-overhead against deterministic schedulers remains poorly understood. We establish a unified theoretical and empirical phase diagram across two physically distinct domains---2D diffusion-inversion PDEs (7,056 unique solves) and real 20,640-row tabular ML under distribution shift (68,308 formal pipeline fits across four blind studies)---two independent frontier model families (\texttt{gpt-6.2-sol} and \texttt{deepseek-flash}), three policy representations (scalar DSL, unconstrained AST-sandboxed Python, and host-guarded code hooks), and four amortization horizons ($T \in \{1, 2, 3, \infty\}$) under strict blind holdout isolation. First, under sub-coverage budgets ($B < NG$), structured shortlist-confirmation scheduling dominates flat screening (+29.17\,pp on PDE, +12.50\,pp on ML). Second, in stationary or loose-coverage regimes where strong deterministic priors suffer little structural mismatch, both scalar rewriting (-4.17 to -16.67\,pp) and unconstrained code synthesis (-12.50 to -27.08\,pp) lose to deterministic baselines even at zero rewrite cost and zero runtime failures. Behavioral forensics reveal \emph{structural-prior erosion}: free-form Python silently breaks breadth screening, multi-regime coverage, and budget-exhaustion invariants. Third, enforcing these three invariants via an exact host-side feasibility mask $L(s)$ causally rescues unconstrained code collapse (+14.58\,pp under loose drift; +29.17 to +31.25\,pp under tight orthogonal drift) while proving necessary but insufficient when mismatch is weak. When all three prerequisites hold simultaneously---tight sub-coverage (40\% budget coverage) with orthogonal regime drift ($\rho = -0.47$), multi-round amortization ($T \ge 2$), and host invariant masking---guarded code hooks cross cleanly into positive net gain, beating frozen scheduling by +64.58 to +70.83\,pp, scalar rewriting by +52.08 to +66.67\,pp, unconstrained code by +29.17 to +31.25\,pp, and a strong zero-LLM online baseline after rewrite costs (+12.50\,pp, 95\% CI [+2.08, +22.92]\,pp for \texttt{gpt-6.2-sol}).
\end{abstract}

\section{Introduction}
\label{sec:intro}

Iterative agent search spends most of its compute on evaluation rather than generation. When candidate algorithms must clear worst-case thresholds across $G$ heterogeneous operating regimes---such as clean inputs, covariate outliers, label corruption, or out-of-support extrapolation---testing every candidate on every regime requires $NG$ evaluations. Under realistic sub-coverage budgets ($B < NG$), the \emph{evaluation policy} that decides which candidate--regime pair to query next determines whether search finds a robust winner or delivers a brittle specialist.

A natural meta-level proposal is \emph{evaluation-policy self-rewriting}: feed per-regime diagnostics from past rounds back to a frontier language model and let it rewrite its own testing policy---either by tuning structured scheduling parameters or by synthesizing an executable Python allocator. The premise is attractive: if test regimes drift across rounds, an LLM should detect the new bottleneck and outpace a frozen rule. Yet rewriting itself burns budget, learns from sparse feedback ($n \approx 48$ cells), and expands the policy class from a handful of scalars to arbitrary control flow.

\begin{figure}[t]
  \centering
  \includegraphics[width=\textwidth]{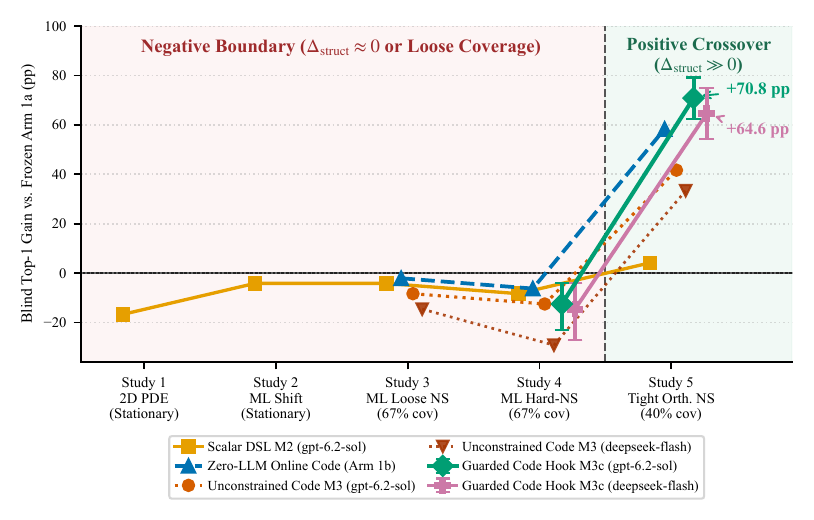}
  \caption{\textbf{Two-sided phase diagram of evaluation-policy self-rewriting across five blind-isolated studies ($T=3$ primary horizon).} Each point shows the paired blind Top-1 gain over the frozen deterministic scheduler (\texttt{Arm 1a}). Left of the dashed boundary ($\Dstruct \approx 0$ or loose 66.7\% coverage), scalar rewriting, unconstrained code synthesis, and even guarded code hooks lose to deterministic scheduling. Right of the boundary (tight 40\% sub-coverage with orthogonal regime drift, $\rho = -0.47$), host-guarded code hooks (\texttt{Arm 3c}) cross sharply into positive net gain across both frontier model families, outperforming frozen scheduling (+64.6 to +70.8\,pp), scalar rewriting, unconstrained code, and the zero-LLM online baseline (\texttt{Arm 1b}).}
  \label{fig:phase_diagram}
\end{figure}

We map the exact conditions under which evaluation-policy self-rewriting loses and wins (Figure~\ref{fig:phase_diagram}). Our evidence spans five blind-isolated studies across two physical domains---2D diffusion-inversion PDEs and 20,640-row California Housing tabular ML under distribution shift---evaluated across two independent frontier model families (\texttt{gpt-6.2-sol}, hereafter GPT-6.2, and \texttt{deepseek-flash}), with zero code runtime failures across every code-synthesis run and strict pre-evaluation sealing before blind settlement.

Our analysis yields four concrete results:
\begin{enumerate}
  \item \textbf{Scheduling Dominance and Stationary Meta-Overfitting (Laws 1--2).} Replacing flat screening ($M_1$) with a deterministic three-phase shortlist-and-confirmation schedule ($M_2$) raises blind Top-1 qualification by +29.17\,pp on PDE (95\% CI [+12.50, +50.00]\,pp) and +12.50\,pp on tabular ML (paired continuous margin -2.69\,pp, CI [-4.37, -1.24]\,pp). Once $M_2$ is in place under stationary distributions, scalar self-rewriting loses to a zero-LLM baseline across both domains, both model families, all rewrite cost tiers (including zero cost), and anti-overfitting prompts (-4.17 to -16.67\,pp).
  \item \textbf{Structural-Prior Erosion in Unconstrained Code Synthesis (Law 3a).} Freeing the LLM to write sandboxed Python ($M_3$) backfires across stationary and alternating non-stationary regimes (-12.50 to -27.08\,pp for \texttt{deepseek-flash}) with zero syntax or runtime errors. The failure is structural: unconstrained code stops early (up to 50.0\% of episodes), collapses screening breadth (down to 8.4/12 or 12.3/20 candidates), and delivers candidates missing entire test regimes (up to 35.4\% of episodes).
  \item \textbf{Exact Host Feasibility Masking (Law 3b).} We derive a zero-leakage lookahead mask $L(s)$ enforced by the host engine that mathematically guarantees full candidate breadth, full multi-regime coverage on delivery, and zero early stopping for any budget $B \ge N + G - 1$, while strictly containing the hand-crafted online baseline (\texttt{Arm 1b}, 0/32 overrides across all horizons). Under loose coverage and weak mismatch (Study~4), the mask causally rescues unconstrained code collapse (+14.58\,pp and -4.86\,pp margin on \texttt{deepseek-flash}) but still trails deterministic baselines, establishing that invariant preservation is necessary but not sufficient.
  \item \textbf{Positive Crossover and Emergent Allocation Mechanics.} Under tight sub-coverage (40\% budget coverage, 15\% shortlist ratio) with real out-of-support extrapolation drift ($\rho = -0.47$, zero Top-5 overlap), all three conditions for positive crossover align: large structural mismatch ($\Dstruct \gg 0$), multi-round amortization ($T \ge 2$), and host invariant masking. At $T=3$ after rewrite costs, guarded code hooks beat frozen scheduling by +70.83\,pp (\texttt{gpt-6.2-sol}) and +64.58\,pp (\texttt{deepseek-flash}), rescue unconstrained code by +29.17\,pp and +31.25\,pp, and outperform the strong zero-LLM online baseline (\texttt{Arm 1b}, itself +58.33\,pp over frozen) by +12.50\,pp (95\% CI [+2.08, +22.92]\,pp) and +6.25\,pp. Forensic replay shows why: both models cut pre-screening probe tax and concentrate confirmation depth on 2.77 finalists rather than spreading budget across 3.52 finalists.
\end{enumerate}

\section{Problem Formulation, Policy Hierarchy, and Related Work}
\label{sec:formulation}

\subsection{Sub-Coverage Heterogeneous Evaluation}
In each search round $t \in \{1, \dots, R\}$, an evaluation policy $\pi$ faces a pool of $N$ candidate solutions $\mathcal{C}_t$ and $G$ distinct operating regimes $\mathcal{G} = \{g_1, \dots, g_G\}$. Querying candidate $c \in \mathcal{C}_t$ on a specific instance $x$ drawn from regime $g$ consumes one unit of budget and returns a scalar relative loss $\ell(c, x)$ (in percentage points relative to a frozen domain reference). We operate in the \emph{sub-coverage regime} $B < NG$: the policy cannot inspect every candidate on every regime within budget $B$.

At budget exhaustion (or early stop), $\pi$ delivers one candidate $\hat{c}_t \in \mathcal{C}_t$, which is evaluated on an unsealed blind holdout panel across all $G$ regimes. Let $\bar{\ell}_g(c)$ be candidate $c$'s mean blind loss on regime $g$, and $\bar{\ell}_{\mathrm{all}}(c) = \frac{1}{G}\sum_{g=1}^G \bar{\ell}_g(c)$ its equal-weighted overall loss. Given domain thresholds $(\tau_{\mathrm{grp}}, \tau_{\mathrm{all}})$, candidate $c$'s \emph{signed worst-case constraint margin} is
\begin{equation}
  \mpp(c) = \max\!\left(\max_{g \in \mathcal{G}} \bigl(\bar{\ell}_g(c) - \tau_{\mathrm{grp}}\bigr),\; \bar{\ell}_{\mathrm{all}}(c) - \tau_{\mathrm{all}}\right).
  \label{eq:margin}
\end{equation}
A delivery \emph{qualifies} ($\mathrm{Top1} = 1$) iff $\mpp(\hat{c}_t) \le 0$. Lower (more negative) $\mpp$ indicates safer worst-regime margin; large positive $\mpp$ indicates catastrophic tail failure on at least one unverified regime.

\paragraph{Amortized Rewrite Accounting.}
Rewriting $\pi$ once from historical feedback incurs a fixed meta-cost $\Crw$ in evaluation-unit equivalents (primary charge $\Crw = 6$ units). When the rewritten policy is deployed over $T$ subsequent rounds without further rewriting, its net per-round evaluation budget is $B_{\mathrm{net}}(T) = B_0 - \Crw / T$. We evaluate four amortization horizons: $T=1$ (full cost charged immediately), $T=2$, $T=3$ (primary horizon), and $T=\infty$ (zero rewrite cost, isolating pure policy quality from meta-overhead). Deterministic zero-LLM baselines always keep the full budget $B_0$.

\subsection{Policy Representation Hierarchy}
To isolate expressiveness from control-flow safety, we study four nested evaluation-policy classes summarized in Table~\ref{tab:hierarchy}. All candidate IDs, regime names, and instance IDs are bijectively anonymized per chain so neither deterministic rules nor LLMs can memorize domain labels.

\begin{table}[t]
  \centering
  \footnotesize
  \setlength{\tabcolsep}{4pt}
  \caption{\textbf{Hierarchy of evaluation-policy representations.} Moving from $M_1$ to $M_2$ adds deterministic three-phase scheduling. Moving from $M_2$ to $M_3$ opens free-form Python control flow. $M_{3c}$ retains full Python scoring expressiveness while enforcing exact lookahead feasibility invariants in the host.}
  \label{tab:hierarchy}
  \begin{tabular}{@{}l p{2.7cm} p{2.9cm} p{3.5cm} p{3.4cm}@{}}
    \toprule
    \textbf{Class} & \textbf{Control Flow} & \textbf{LLM Action Space} & \textbf{Invariants Guaranteed} & \textbf{Primary Role} \\
    \midrule
    $M_1$ & Flat screening & None / static & None & Flat baseline \\
    $M_2$ & 3-phase shortlist + confirm & 12-param JSON DSL & Full screen, full cov., no early stop & Scalar RSI (\texttt{Arm 2a/2b}) \\
    $M_3$ & Free-form Python & \texttt{def choose(ctx)} ($\le$2k AST) & Sandbox safety only & Unconstrained code (\texttt{Arm 3a/3b}) \\
    $M_{3c}$ & Host mask $L(s)$ + hook & \texttt{def choose(ctx)} ($\le$2k AST) & Exact breadth, coverage, full budget & Guarded code (\texttt{Arm 3c}) \\
    \bottomrule
  \end{tabular}
\end{table}

\begin{itemize}
  \item \textbf{Deterministic baselines.} \texttt{Arm 1a} (\texttt{Frozen-M2}) fixes $M_2$'s regime screening order and shortlist size $k$ from Round-1 data alone. \texttt{Arm 1b} (\texttt{Online-Code}) is a compact hand-crafted Python rule (668 AST nodes in Studies~3--4; 1,167 in Study~5) that probes regimes online from anonymous observations and cross-round statistics (\texttt{history\_summary}) before running shortlist confirmation.
  \item \textbf{Aggregate vs.\ per-regime feedback.} To verify that any LLM gain comes from regime structure rather than generic prompt variance, aggregate arms (\texttt{Arm 2 / 2a / 3a}) receive only permutation-invariant summary statistics (verified byte-identical under all $3! = 6$ regime relabelings across 144--192 checks with zero identifier leaks), whereas per-regime arms (\texttt{Arm 3 / 2b / 3b / 3c}) receive anonymous per-regime loss and failure diagnostics.
\end{itemize}

\subsection{Related Work}
Our study connects three active research lines while keeping its scope sharply bounded.

\paragraph{Recursive Self-Improving Coding Agents.}
Recent systems such as the Darwin G\"odel Machine \citep{zhang2025dgm}, the Huxley-G\"odel Machine \citep{wang2025hgm}, SICA \citep{robeyns2025sica}, and G\"odel Agent \citep{yin2024godel} rewrite full coding agent scaffolds across open-ended software benchmarks. Those works optimize candidate-generating codebases under large compute budgets; we isolate a distinct, lower-level question---rewriting the \emph{evaluation policy itself} under tight equal-budget accounting and strong zero-LLM schedulers over short horizons ($T \le 3$). Our negative results do not extrapolate to multi-generation open-ended codebase evolution.

\paragraph{Budget-Efficient Evaluation in LLM Search.}
Several concurrent 2026 studies optimize evaluation compute in evolutionary LLM loops, including EvoAlloc \citep{evoalloc2026} and EvalAlloc \citep{evalalloc2026} for adaptive test-item allocation, Janus \citep{janus2026} and SpecRSI \citep{specrsi2026} for surrogate or speculative filtering, and HarnessPro \citep{harnesspro2026} for evaluation harness engineering. These methods focus on subsampling items or accelerating verification within a fixed outer control structure. We ask the complementary question: what happens when the LLM rewrites the outer allocation control flow itself, and what structural guardrails are required for code-level adaptation to beat deterministic allocation?

\paragraph{Multi-Regime Evaluation and Multi-Fidelity HPO.}
Successive Halving \citep{jamieson2016nonstochastic}, Hyperband \citep{li2018hyperband}, Freeze-Thaw BO \citep{swersky2014freeze}, and recent heterogeneous instance clustering such as DyCA \citep{dyca2026} allocate budget across fidelities or instance clusters under fixed parametric schedules. Our setting introduces two coupled constraints absent from standard multi-fidelity HPO: hard worst-regime qualification across $G$ heterogeneous regimes under sub-coverage ($B < NG$), and abrupt cross-round shifts in which regime acts as the dominant killer.

\section{Theoretical Characterization}
\label{sec:theory}

We characterize evaluation-policy rewriting via four concise results whose full proofs appear in Appendix~\ref{app:proofs}. Together they predict both the negative boundary under weak mismatch and the exact horizon crossover under strong orthogonal drift.

\begin{proposition}[Sub-Coverage Blindness of Flat Screening]
\label{prop:1a}
Let $B < NG$ and suppose at least one regime $g^\star \in \mathcal{G}$ separates qualified candidates from unqualified specialists by a positive failure gap. Any uniform flat policy ($M_1$) that allocates queries without multi-phase shortlisting leaves at least $N - \lfloor B/G \rfloor$ candidates without full $G$-regime verification, inducing a non-vanishing worst-regime qualification error floor bounded below by the fraction of unqualified candidates unscreened on $g^\star$.
\end{proposition}

\begin{theorem}[Shortlist Confirmation Decay under $M_2$]
\label{thm:1b}
Suppose $M_2$ screens all $N$ candidates on the bottleneck regime $g^\star$, promotes a shortlist $\mathcal{S}$ of size $k$ containing at least one qualified candidate with screening failure probability $\varepsilon_{\mathrm{screen}}$, completes full $G$-regime coverage on $\mathcal{S}$, and allocates $m$ independent $\sigma^2$-sub-Gaussian confirmation observations on $g^\star$ to each of the $q \le k$ uncertain shortlisted candidates satisfying $|\mu_{g^\star}(c) - \tau_{\mathrm{grp}}| \ge \Delta > 0$. Then the blind worst-regime misselection probability satisfies
\begin{equation}
  \mathbb{P}\!\left(\mpp(\hat{c}) > 0\right) \;\le\; \varepsilon_{\mathrm{screen}} + 2q\exp\!\left(-\frac{m\Delta^2}{2\sigma^2}\right) + \varepsilon_{\mathrm{other}},
  \label{eq:thm1b}
\end{equation}
where $\varepsilon_{\mathrm{other}}$ captures non-bottleneck regime violations among shortlisted candidates.
\end{theorem}

Theorem~\ref{thm:1b} explains why $M_2$ sharply outperforms flat screening ($M_1$) once $B \ge N + k(G-1)$: concentrating confirmation depth $m$ on a small shortlist drives bottleneck error down exponentially.

\begin{theorem}[Stationary Meta-Overfitting Barrier]
\label{thm:2a}
Let $\pi_{\mathrm{det}}$ be a frozen deterministic baseline with expected blind qualification utility $U(\pi_{\mathrm{det}})$, and let an agent select $\hat{\pi} \in \Pi$ from $n$ sparse historical feedback cells under rewrite cost $\Crw$ with marginal utility rate $\lambda > 0$. Define the structural headroom $\Dstruct = \sup_{\pi \in \Pi} U(\pi) - U(\pi_{\mathrm{det}})$. With probability at least $1 - \alpha$ over finite-sample feedback noise,
\begin{equation}
  U(\hat{\pi}; B_0 - \Crw) - U(\pi_{\mathrm{det}}; B_0) \;\le\; \Dstruct - \lambda \Crw + O\!\left(\sqrt{\frac{\log(|\Pi|/\alpha)}{n}}\right),
  \label{eq:thm2a}
\end{equation}
and when $\Dstruct = 0$ (stationary regime with a near-optimal deterministic prior), empirical risk minimization over a large class $|\Pi|$ incurs strictly positive meta-regret $R_{\mathrm{meta}}(|\Pi|, n) > 0$, yielding strictly negative expected net gain even at $\Crw = 0$.
\end{theorem}

\begin{proposition}[Non-Stationary Horizon Crossover with Structural Erosion]
\label{prop:2b}
Suppose a policy rewritten once from post-shift evidence is deployed over $T$ rounds with per-round net budget $B_0 - \Crw/T$. When free-form code synthesis violates hard structural invariants, it incurs an additional policy-class erosion penalty $\Derosion \ge 0$. Positive expected net gain requires
\begin{equation}
  \Dstruct \;>\; R_{\mathrm{meta}}(|\Pi|, n) + \Derosion + \frac{\lambda \Crw}{T}.
  \label{eq:prop2b}
\end{equation}
\end{proposition}

\begin{corollary}[Crossover Horizon $T^\star$]
\label{cor:2c}
Whenever $\Dstruct > R_{\mathrm{meta}}(|\Pi|, n) + \Derosion$, expected net gain is negative for $T < T^\star$ and turns strictly positive for all $T \ge T^\star$, where
\begin{equation}
  T^\star = \left\lceil \frac{\lambda \Crw}{\Dstruct - R_{\mathrm{meta}}(|\Pi|, n) - \Derosion} \right\rceil.
  \label{eq:cor2c}
\end{equation}
If $\Derosion \ge \Dstruct - R_{\mathrm{meta}}$, no finite horizon $T$ achieves positive net gain.
\end{corollary}

\begin{figure}[t]
  \centering
  \includegraphics[width=\textwidth]{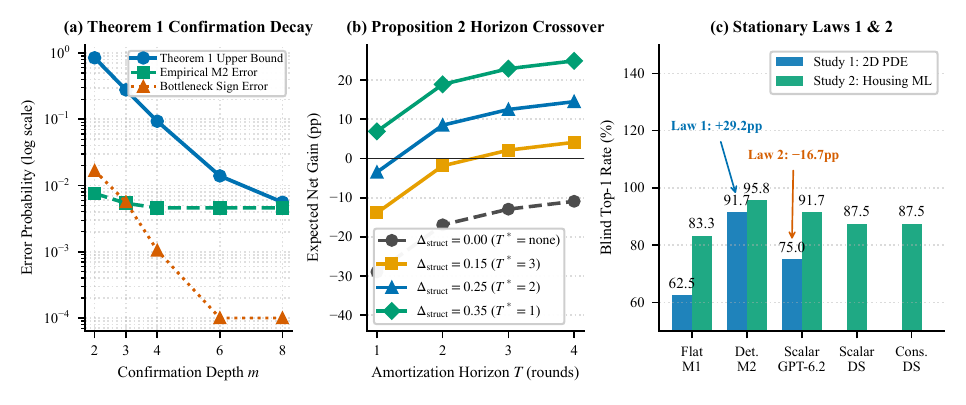}
  \caption{\textbf{Numerical theory verification and stationary empirical laws.} \textbf{(a)} Non-vacuous Monte Carlo sweep for Theorem~\ref{thm:1b} ($\Delta=3.0, \sigma=2.0, k=4$, 5,000 trials/budget): the analytical upper bound drops from 0.8478 ($m=2$) to 0.0056 ($m=8$), tightly bounding empirical $M_2$ error (0.0076 to 0.0046). \textbf{(b)} Exact horizon crossover verification for Proposition~\ref{prop:2b} ($K=256, n=48, \Crw=6$): empirical crossover rounds match $T^\star \in \{\mathrm{none}, 3, 2, 1\}$ for $\Dstruct \in \{0.00, 0.15, 0.25, 0.35\}$. \textbf{(c)} Stationary cross-domain replication across 2D Diffusion PDE (Study~1) and California Housing ML (Study~2): $M_2$ scheduling delivers +29.2\,pp and +12.5\,pp gains (Law~1), while scalar self-rewriting consistently loses to deterministic $M_2$ across models and conservative prompting (Law~2).}
  \label{fig:theory_stationary}
\end{figure}

\paragraph{Non-Vacuous Monte Carlo Verification.}
Before running live LLM experiments, we verified Theorems~\ref{thm:1b}--\ref{thm:2a} and Proposition~\ref{prop:2b} numerically (Figure~\ref{fig:theory_stationary}a--b). Under a non-vacuous SNR sweep ($\Delta=3.0, \sigma=2.0, k=4$, 5,000 trials per budget), Theorem~\ref{thm:1b}'s upper bound decays from $0.8478$ ($m=2$) to $0.0056$ ($m=8$) while bounding empirical $M_2$ error ($0.0076 \to 0.0046$). Across 12 stationary Hoeffding sweeps ($|\Pi| \in \{4, 32, 256\}$, $n \in \{48, 250, 1000, 4000\}$), Theorem~\ref{thm:2a} achieves 100\% empirical coverage ($\ge 95\%$ nominal) and strictly negative net gain for large $|\Pi|$. Under non-stationary drift ($|\Pi|=256, n=48, \Crw=6, \lambda=0.04$), simulated crossover horizons match Corollary~\ref{cor:2c} exactly: $T^\star = \text{none}, 3, 2, 1$ for $\Dstruct = 0.00, 0.15, 0.25, 0.35$.

\section[The Negative Boundary: Scheduling Dominance, Meta-Overfitting, and Structural-Prior Erosion]{The Negative Boundary: Scheduling Dominance,\\Meta-Overfitting, and Structural-Prior Erosion}
\label{sec:negative}

We test the left side of the phase diagram across four blind-isolated studies spanning two real domains and two frontier model families. In every study, all search deliveries are cryptographically sealed before unsealing the holdout blind panel, with zero blind accesses during search (audit timestamps in Appendix~\ref{app:audit}). All paired confidence intervals use 10,000 chain-level bootstrap resamples.

\subsection{Domains and Stationary Replication (Studies 1--2)}
\paragraph{Study 1: 2D Diffusion-Inversion PDE.}
Candidates are 48 distinct numerical inverse solvers evaluated against a frozen Huber-TV reference across $G=3$ physical regimes (\texttt{clean\_sharp}, \texttt{noisy\_gaussian}, \texttt{noisy\_outlier}), scored by $(\mathrm{SSIM} + R^2 + 1 - \mathrm{relL2})/3$ across 24 paired chains ($N=12$, $B_0=30$, $\Crw=6$) and settled on two independent blind panels (7,056 unique PDE solves, 211,680 forward/adjoint pairs).

\paragraph{Study 2: California Housing Tabular ML under Distribution Shift.}
Using the full 20,640-row California Housing dataset partitioned into strictly disjoint Census-block splits (zero row overlap), candidates are 48 real \texttt{scikit-learn} regression pipelines spanning four equal-sized families (linear/Huber/Ridge, tree/GBDT, kernel SVR, and MLP/kNN; 12 pipelines each) with distinct scalers and loss functions. Pipelines are tested across $G=3$ regimes (\texttt{clean\_id}, \texttt{covariate\_outlier}, \texttt{label\_noise\_shift}) across 24 chains in two disjoint 12-chain blocks (10,656 pipeline fits) using both \texttt{gpt-6.2-sol} and \texttt{deepseek-flash}, plus an explicit anti-overfitting conservative prompt arm (\texttt{Arm 3 Cons.}).

\begin{table}[t]
  \centering
  \scriptsize
  \setlength{\tabcolsep}{3pt}
  \caption{\textbf{Stationary cross-domain results (Studies 1--2, $n=24$ chains each).} Structured scheduling ($M_2$) dominates flat screening ($M_1$) on both domains (Law~1). Once $M_2$ is in place, scalar self-rewriting loses to deterministic \texttt{Arm 1a} across both domains, both frontier models, zero rewrite cost ($B=24$ vs.\ $24$), and conservative prompting (Law~2). Asterisks ($^*$) mark 95\% bootstrap CIs strictly excluding 0.}
  \label{tab:stationary}
  \begin{tabular}{@{}p{3.8cm}ccc@{}}
    \toprule
    \textbf{Arm / Paired Contrast} & \textbf{\shortstack{Study 1: PDE\\(\texttt{gpt-6.2-sol})}} & \textbf{\shortstack{Study 2: ML\\(\texttt{gpt-6.2-sol})}} & \textbf{\shortstack{Study 2: ML\\(\texttt{deepseek-flash})}} \\
    \midrule
    Flat $M_1$ ($B=30$) & 62.50\% (P90 +1.96\,pp) & 83.33\% (mean -3.96\,pp) & \emph{(shared baseline)} \\
    Det.\ $M_2$ (\texttt{Arm 1a}, $B=30$) & \textbf{91.67\%} (P90 -0.60\,pp) & \textbf{95.83\%} (mean -6.65\,pp) & \emph{(shared baseline)} \\
    Det.\ $M_2$ Zero-Cost ($B=24$) & 91.67\% & 95.83\% & \emph{(shared baseline)} \\
    Scalar Agg.\ (\texttt{Arm 2}, $B=24$) & 79.17\% (max +48.15\,pp) & 87.50\% (mean -5.89\,pp) & 87.50\% (mean -5.73\,pp) \\
    Scalar Per-Reg.\ (\texttt{Arm 3}, $B=24$) & 75.00\% (P90 +1.89\,pp) & 91.67\% (mean -6.13\,pp) & 87.50\% (mean -5.91\,pp) \\
    Scalar Cons.\ (\texttt{Arm 3 Cons.}, $B=24$) & --- & --- & 87.50\% (mean -5.60\,pp) \\
    \midrule
    $H_{C2}$ ($M_2 - M_1$, Law~1) & \textbf{+29.17\,pp$^*$} [+12.50, +50.00] & \textbf{+12.50\,pp} [0.00, +25.00] & margin \textbf{-2.69\,pp$^*$} [-4.37, -1.24] \\
    $H_B$ (Scalar $-$ Det.\ $B=30$, Law~2) & \textbf{-16.67\,pp$^*$} [-33.33, -4.17] & -4.17\,pp [-12.50, 0.00] & -8.33\,pp [-20.83, 0.00] \\
    $H_B$ Zero-Cost ($B=24$ vs.\ $24$) & \textbf{-16.67\,pp$^*$} [-33.33, -4.17] & -4.17\,pp [-12.50, 0.00] & -8.33\,pp [-20.83, 0.00] \\
    $H_{\mathrm{cons}}$ Margin (Cons.\ $-$ Det.) & --- & --- & \textbf{+1.05\,pp$^*$} [+0.13, +2.22] worse \\
    \bottomrule
  \end{tabular}
\end{table}

\paragraph{Results (Table~\ref{tab:stationary} and Figure~\ref{fig:theory_stationary}c).}
On PDE, replacing $M_1$ with $M_2$ improves blind qualification by +29.17\,pp ($22/24$ vs.\ $15/24$, exact McNemar $p=0.0156$ on both independent panels), cuts P90 margin from +1.96\,pp to -0.60\,pp, and eliminates tail failures $>5$\,pp ($1/24 \to 0/24$). On tabular ML, $M_2$ reaches 95.83\% ($23/23$ solvable chains; one chain has no qualifying candidate) versus 83.33\% for $M_1$, improving paired continuous margin by -2.69\,pp (95\% CI [-4.37, -1.24]\,pp).

Against deterministic $M_2$, scalar self-rewriting fails across every setting. On PDE, \texttt{Arm 3} drops -16.67\,pp (95\% CI [-33.33, -4.17]\,pp) against \texttt{Arm 1a} at $B=30$, at zero rewrite cost ($B=24$), and at equal wall-clock time ($B_{\mathrm{eq}} = 76$, reflecting a 52.2$\times$ ratio of 23.27\,s LLM latency to 0.446\,s PDE solve time). On ML, \texttt{Arm 3} trails deterministic $M_2$ by -4.17\,pp (\texttt{gpt-6.2-sol}) and -8.33\,pp (\texttt{deepseek-flash}), even at zero rewrite cost. Conservative prompting eliminates aggressive fast-pruning ($14/24 \to 0/24$ chains) yet leaves Top-1 unchanged at 87.50\% and worsens continuous margin by +1.05\,pp (95\% CI [+0.13, +2.22]\,pp). The mechanism matches Theorem~\ref{thm:2a}: on 48 noisy Round-1 cells, deterministic \texttt{Arm 1a} identifies the true bottleneck (\texttt{covariate\_outlier}) as the Phase-1 screening regime in 22/24 chains, whereas \texttt{gpt-6.2-sol} selects it in 15/24, \texttt{deepseek-flash} in 10/24, and conservative \texttt{deepseek-flash} in 9/24.

\subsection{Unconstrained Code-Level RSI and Structural-Prior Erosion (Study 3)}
To test whether richer policy expressiveness overcomes scalar limits under distribution shift, Study~3 runs a $2 \times 2 \times 5$-round factorial experiment on California Housing (28,440 pipeline fits; 16 paired chains per condition $\times$ 3 blind rounds $r_3\text{--}r_5$ = 48 blind episodes per arm; $N=12, G=3, B_0=24$). We cross \emph{environment} (Stationary vs.\ Alternating Non-Stationary, flipping the active killer between \texttt{covariate\_outlier} and \texttt{label\_noise\_shift} with a +44.54\,pp physical contrast) against \emph{representation} (Scalar $M_2$ vs.\ Unconstrained AST-sandboxed Python $M_3$: \texttt{def choose(context) -> action}, capped at 2,000 AST nodes).

Across all 28,440 fits, synthesized Python incurs \textbf{zero runtime failures} (median 1,158.5 AST nodes for \texttt{deepseek-flash}, 1,247.5 for \texttt{gpt-6.2-sol}, max step latency 4.2\,ms). Despite syntactic perfection, unconstrained code loses across both conditions and every horizon $T \in \{1, 2, 3, \infty\}$:
\begin{itemize}
  \item \textbf{\texttt{deepseek-flash} Code $M_3$ vs.\ Scalar $M_2$:} Stationary $T_\infty$ drops -27.08\,pp (62.50\% vs.\ 89.58\%, 95\% CI [-43.75, -10.42]\,pp); Non-Stationary drops -14.58\,pp at $T_3$ (85.42\% vs.\ 100.0\%, CI [-29.17, -4.17]\,pp) and -12.50\,pp at $T_\infty$ (87.50\% vs.\ 100.0\%, CI [-27.08, -2.08]\,pp).
  \item \textbf{\texttt{gpt-6.2-sol} Code $M_3$ vs.\ Deterministic Baselines:} While outperforming \texttt{deepseek-flash} (+25.0\,pp stationary $T_\infty$), \texttt{gpt-6.2-sol} Code $M_3$ still trails Frozen $M_2$ at $T_3$ (-8.33\,pp, 95\% CI [-16.67, -2.08]\,pp in NS; -9.52\,pp, CI [-16.67, -2.38]\,pp on the 14/16 pure chains; Appendix~\ref{app:sensitivity}) and trails Scalar $M_2$ at every horizon (-4.17 to -8.33\,pp).
\end{itemize}

\begin{figure}[t]
  \centering
  \includegraphics[width=\textwidth]{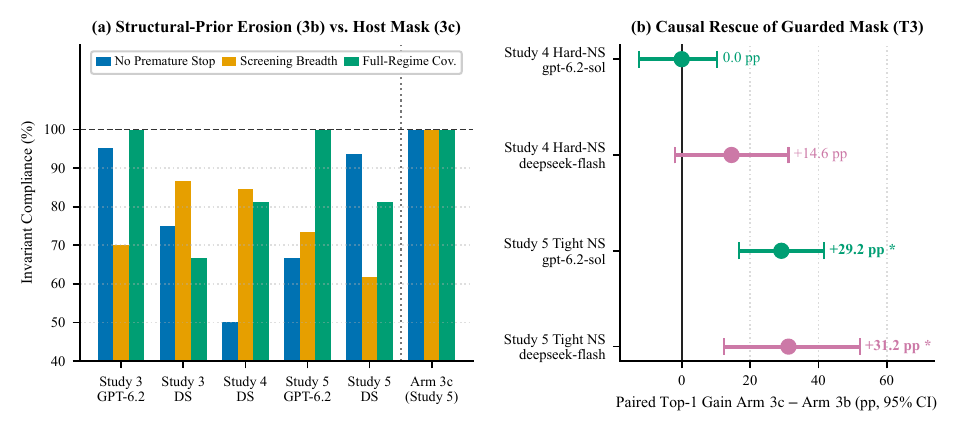}
  \caption{\textbf{Structural-prior erosion and causal rescue by host feasibility masking.} \textbf{(a)} Unconstrained Python (\texttt{Arm 3b}) silently degrades three invariants preserved at 100\% by deterministic baselines and \texttt{Arm 3c}: budget exhaustion (no early stop), full candidate screening breadth, and full multi-regime coverage on delivery. \textbf{(b)} Paired causal rescue $H_{\mathrm{guard}} = \texttt{Arm 3c} - \texttt{Arm 3b}$ ($T=3$, 95\% bootstrap CI). Locking the three invariants in the host rescues +14.6\,pp under loose drift (Study~4, \texttt{deepseek-flash}) and delivers statistically significant +29.2\,pp (\texttt{gpt-6.2-sol}) and +31.2\,pp (\texttt{deepseek-flash}) gains under tight orthogonal drift (Study~5).}
  \label{fig:erosion}
\end{figure}

\paragraph{Forensic Mechanism: Structural-Prior Erosion.}
Inspecting execution traces at $T_\infty$ ($B=24$) exposes why zero-crash code fails (Figure~\ref{fig:erosion}a). Hand-crafted \texttt{Arm 1b} maintains 0.0\% early stopping (24.0/24 buys), 12.0/12 unique candidates screened, and 100.0\% 3-regime coverage on delivered candidates. Once freed from $M_2$'s control skeleton, LLM-written code silently erodes all three invariants:
\begin{enumerate}
  \item \emph{Premature stopping:} \texttt{deepseek-flash} terminates before exhausting budget in 22.9\% (S) and 25.0\% (NS) of episodes (4.2\%--4.8\% for \texttt{gpt-6.2-sol});
  \item \emph{Candidate-breadth collapse:} \texttt{gpt-6.2-sol} screens only 8.4/12 candidates in NS (10.4/12 in S), and \texttt{deepseek-flash} screens 9.0--10.4/12;
  \item \emph{Missing-regime delivery:} \texttt{deepseek-flash} delivers candidates missing at least one regime in 35.4\% (S) and 33.3\% (NS) of episodes (64.6\%--66.7\% coverage).
\end{enumerate}

\subsection{Causal Mask Test under Loose Coverage: Necessary, Not Sufficient (Study 4)}
Study~3's non-stationary condition had a ceiling confound: turning off inactive corruptions raised qualifying candidates $K_{\mathrm{blind}}$ to $\{14, 17, 13\}/48$, allowing \texttt{Arm 1a} to score 100.0\%. Study~4 removes that ceiling via non-blind threshold calibration on $r_1/r_2$ only ($\tau_{\mathrm{grp}} = 6.0, \tau_{\mathrm{all}} = 1.5$, physical flip +32.81\,pp), yielding $K_{\mathrm{blind}} = \{8, 5, 5\}/48$ and an 85.42\% ($41/48$) solvable ceiling across 14,220 fits with zero runtime failures and zero transport fallbacks on both models. Study~4 also introduces our host-enforced feasibility mask \texttt{Arm 3c} (formalized in Section~\ref{sec:positive}) to test structural-prior erosion causally.

\begin{table}[t]
  \centering
  \footnotesize
  \setlength{\tabcolsep}{4pt}
  \caption{\textbf{Study 4 (Hard-NS under loose 66.7\% coverage, $N=12, G=3, B_0=24$, $T=3$ primary horizon).} \texttt{Arm 3c} enforces 100\% invariant compliance across 288/288 deliveries and rescues \texttt{deepseek-flash} unconstrained collapse (+14.58\,pp Top-1, -4.86\,pp margin), yet both models' \texttt{Arm 3c} still trail deterministic \texttt{Arm 1a} (-12.50 to -14.58\,pp$^*$) and \texttt{Arm 1b} (-6.25 to -8.33\,pp). Note that \texttt{Arm 1a} wins solvable Top-1 (saving probe tax) while suffering catastrophic tail collapse on unsolvable drifted pools (mean margin +1.12\,pp; chain-max +29.47\,pp; raw single-pool failures +49.6 to +98.0\,pp).}
  \label{tab:e0015}
  \begin{tabular}{@{}lrrrrr@{}}
    \toprule
    \textbf{Policy Arm} & \textbf{\shortstack{$T_3$ Top-1\\(\%)}} & \textbf{\shortstack{$T_\infty$ Top-1\\(\%)}} & \textbf{\shortstack{$T_3$ $\bar{m}_{\mathrm{pp}}$\\(P90)}} & \textbf{\shortstack{Early\\Stop (\%)}} & \textbf{\shortstack{Breadth /\\3-Reg (\%)}} \\
    \midrule
    \texttt{Arm 1a} (Frozen $M_2$, $B=24$) & \textbf{83.33} & \textbf{83.33} & +1.116 (+15.05) & 0.0 & 12.00 / 100.0 \\
    \texttt{Arm 1b} (Online Code, $B=24$) & 77.08 & 77.08 & -1.123 (+2.31) & 0.0 & 11.98 / 100.0 \\
    \texttt{gpt-6.2-sol} Scalar (\texttt{2b}) & 75.00 & 75.00 & \textbf{-1.973} (+0.51) & 0.0 & 12.00 / 100.0 \\
    \texttt{gpt-6.2-sol} Code (\texttt{3b}) & 70.83 & 75.00 & -1.229 (+0.99) & 6.25 & 8.85 / 100.0 \\
    \texttt{gpt-6.2-sol} Guarded (\texttt{3c}) & 70.83 & 70.83 & -1.847 (+0.74) & \textbf{0.0} & \textbf{12.00 / 100.0} \\
    \texttt{deepseek-flash} Scalar (\texttt{2b}) & 72.92 & 72.92 & -1.792 (+0.18) & 0.0 & 12.00 / 100.0 \\
    \texttt{deepseek-flash} Code (\texttt{3b}) & 54.17 & 58.33 & +4.541 (+18.86) & 50.00 & 10.15 / 81.25 \\
    \texttt{deepseek-flash} Guarded (\texttt{3c}) & 68.75 & 70.83 & -0.317 (+2.32) & \textbf{0.0} & \textbf{12.00 / 100.0} \\
    \bottomrule
  \end{tabular}
\end{table}

Table~\ref{tab:e0015} establishes three findings:
\begin{enumerate}
  \item \textbf{Causal rescue of erosion.} Unconstrained \texttt{deepseek-flash} (\texttt{3b}) suffers 50.0\% early stopping and 81.25\% 3-regime coverage, collapsing to 54.17\% Top-1 ($\bar{m}_{\mathrm{pp}} = +4.541$). Enforcing the host mask (\texttt{3c}) restores 0.0\% early stopping, 12.0/12 breadth, and 100.0\% coverage across all 288 deliveries, lifting \texttt{deepseek-flash} by +14.58\,pp (95\% CI [-2.08, +31.25]\,pp; +14.29\,pp on the $n=14$ pure-code subset) and improving continuous margin by -4.86\,pp (+4.541 $\to$ -0.317). On \texttt{gpt-6.2-sol}, \texttt{3c} restores 12.0/12 breadth (from 8.85/12) and delivers 7/7 exact minimax-optimal choices on all unsolvable pools ($\max m = +1.29$\,pp).
  \item \textbf{Top-1 vs.\ tail-safety decoupling under loose coverage.} Even after threshold calibration, the geometry ($N=12, G=3, B=24$, 66.7\% coverage, $k/N = 33.3\%$) leaves \texttt{Arm 1a} strong on solvable pools (40/41 = 97.6\%; 83.33\% overall) because a wide shortlist catches qualified candidates even when Phase-1 screening uses the wrong regime, while \texttt{Arm 1b} pays a 9-buy (37.5\%) per-round probe tax (-6.25\,pp Top-1, CI [-14.58, +2.08]\,pp). Yet on the three unsolvable drifted $r_4$ pools, frozen \texttt{Arm 1a} suffers +49.6 to +98.0\,pp worst-margin explosions (dragging its mean margin to +1.116\,pp), whereas \texttt{Arm 1b} (-1.123\,pp), scalar \texttt{2b} (-1.973 / -1.792\,pp), and guarded \texttt{3c} (-1.847 / -0.317\,pp) protect the tail.
  \item \textbf{Guardrails alone cannot create positive crossover when $\Dstruct \approx 0$.} Even with zero rewrite cost ($T_\infty$) and mathematically guaranteed invariants, both models' \texttt{Arm 3c} significantly trail \texttt{Arm 1a} (-12.50\,pp, CI [-22.92, -4.17]\,pp for \texttt{gpt-6.2-sol}; -12.50\,pp, CI [-27.08, -2.08]\,pp for \texttt{deepseek-flash}), trail \texttt{Arm 1b} (-6.25\,pp), and are Pareto-dominated on both Top-1 and mean margin by 12-parameter scalar \texttt{Arm 2b}.
\end{enumerate}

The diagnosis is sharp: Study~4 did not violate Proposition~\ref{prop:2b}---it confirmed that 66.7\% coverage and round-1-aligned alternating shifts keep $\Dstruct$ too small on solvable pools for any adaptive policy to overcome probing and meta-overfitting overhead. We next construct the exact geometric regime where $\Dstruct \gg 0$ holds cleanly.

\section{Positive Crossover: Exact Host Masking under Tight Orthogonal Drift}
\label{sec:positive}

\subsection{Exact Lookahead Feasibility Mask $L(s)$}
To eliminate $\Derosion$ without leaking any score, ranking, or baseline heuristic to the LLM, we define a purely combinatorial host-side feasibility mask over the current coverage state $s$. Let $U(s) = |\{i \in \mathcal{C} : r_i(s) = 0\}|$ be the number of candidates with zero observations so far, where $r_i(s) \in \{0, 1, \dots, G\}$ is the number of distinct regimes observed on candidate $i$, and let $E(s) \subseteq \mathcal{C}$ be the set of active candidates still eligible to attain full $G$-regime coverage. The minimum remaining budget required to finish screening all unseen candidates and ensure at least one candidate achieves full $G$-regime coverage is
\begin{equation}
  \Lmask \;=\; U(s) + \min_{i \in E(s)} \Bigl(G - r_i(s) - \mathbf{1}[r_i(s) = 0]\Bigr).
  \label{eq:lmask}
\end{equation}
At each step with remaining budget $b_{\mathrm{rem}}$, the host filters the candidate--regime action space $\mathcal{A}(s)$ to the exact feasible set $\mathcal{A}_{\mathrm{feas}}(s) = \{a \in \mathcal{A}(s) : L(s \oplus a) \le b_{\mathrm{rem}} - 1\}$, prohibits early stopping whenever $b_{\mathrm{rem}} > 0$ and $\mathcal{A}_{\mathrm{feas}}(s) \neq \emptyset$, and hands only $\mathcal{A}_{\mathrm{feas}}(s)$ to the LLM-synthesized hook \texttt{choose(context)}.

\begin{lemma}[Exact Invariant Preservation and Policy-Space Inclusion]
\label{lem:mask}
For any $(N, G, B)$ satisfying $B \ge B_{\min} = N + G - 1$, executing any sandboxed hook inside $\mathcal{A}_{\mathrm{feas}}(s)$ guarantees by induction on $b_{\mathrm{rem}}$: (i) $0\%$ premature stopping, (ii) $N/N$ unique candidates screened, and (iii) $100\%$ full $G$-regime coverage on the delivered candidate.
\end{lemma}

The proof appears in Appendix~\ref{app:proofs}. Importantly, $L(s)$ depends solely on observation counts, not loss values. In our tight-coverage benchmark below, we audited the hand-crafted online baseline (\texttt{Arm 1b}) through the exact same mask $\mathcal{A}_{\mathrm{feas}}(s)$: it triggered \textbf{0/32 episode overrides} (16 chains $\times$ 2 non-blind preflight rounds) at $T_1$ ($B=28$), \textbf{0/32} at $T_3$ ($B=32$), and \textbf{0/32} at $T_\infty$ ($B=34$), proving that $\texttt{Arm 1b} \in \Pi_{3c}$ strictly.

\subsection{Tight Sub-Coverage Geometry and Orthogonal Extrapolation Drift (Study 5)}
Study~4 revealed why loose coverage masks adaptation value: at $N=12, G=3, B=24$ (66.7\% coverage, $k/N = 33.3\%$), a wide shortlist rescues frozen screening, and alternating $A \to B \to A$ shifts align 2/3 blind rounds with \texttt{Arm 1a}'s Round-1 calibration. We construct a physically grounded benchmark on California Housing with three changes, all verified first on non-blind development splits before touching blind data:

\begin{enumerate}
  \item \textbf{Tight sub-coverage geometry ($N=20, G=4, k=3, B_0=34$).} Budget coverage drops from 66.7\% to \textbf{40.0\%} at $T_3$ ($B=32/80$, 42.5\% at $T_\infty$) and shortlist ratio drops from 33.3\% to \textbf{15.0\%} ($3/20$). Even at $T_1$ ($B=28$), $B > B_{\min} = 23$ holds strictly.
  \item \textbf{Orthogonal fourth regime (\texttt{income\_extrapolation\_shift}).} Using 100\% real Census rows with zero synthetic noise, training folds sample lower-to-mid \texttt{MedInc} quantiles while evaluation folds sample upper \texttt{MedInc} quantiles ($\beta \in [1.35, 1.75]$). Tree and quantile-scaled pipelines (\texttt{HistGBDT}, \texttt{GBDT}) resist outliers in Phase~A but cannot extrapolate linearly out of support; unclipped linear models (\texttt{Ridge}, \texttt{Huber}) extrapolate smoothly in Phase~C but explode under Phase~A outliers. Across the 48 real pipelines, Phase~A vs.\ Phase~C Spearman rank correlation is \textbf{$\rho = -0.4685$} with \textbf{0.0000 Top-5 Jaccard overlap} (physical killer flip contrasts +44.7 to +49.7\,pp).
  \item \textbf{Piecewise-stationary Schedule Y ($r_1=A,\; r_2=B \to r_3=r_4=r_5=C$).} LLMs observe a real $A \to B$ killer flip during search ($r_1 \to r_2$) without prompt hints, then face three persistent blind rounds of orthogonal Phase~C. Both frozen \texttt{Arm 1a} (locked to $A$) and static scalar \texttt{Arm 2b} (at best tracking $B$) mismatch Phase~C, isolating true online adaptation (\texttt{Arm 1b}, \texttt{3b}, \texttt{3c}). A zero-label-leakage pre-split filter removes 16/20,640 (0.0775\%) physically impossible Census typo rows (\texttt{AveOccup} $> 50$ or \texttt{AveRooms} $> 50$), yielding 10 disjoint 2,062-row splits. Non-blind calibration freezes $(\tau_{\mathrm{grp}} = 5.5, \tau_{\mathrm{all}} = 2.5)$, producing $K_{\mathrm{blind}} = \{8, 6, 6\}/48$ and \textbf{48/48 (100.0\%) solvable blind episodes}.
\end{enumerate}

On the non-blind development splits (Figure~\ref{fig:forensics}a), tightening coverage from 62.5\% ($N=12, k/N=33\%$) to 40.0\% ($N=20, k/N=15\%$) on the exact same data collapses an oracle Round-2 static baseline from 40.62\% to 6.25\% and expands \texttt{Arm 1b}'s gain over \texttt{Arm 1a} from +37.50\,pp to \textbf{+53.12\,pp} (95\% CI [+37.50, +68.75]\,pp), while keeping \texttt{Arm 1b} strong on non-drifted $r_1/r_2$ (93.75\% / 87.50\%).

\subsection{Blind Positive Crossover Results}
\begin{figure}[t]
  \centering
  \includegraphics[width=\textwidth]{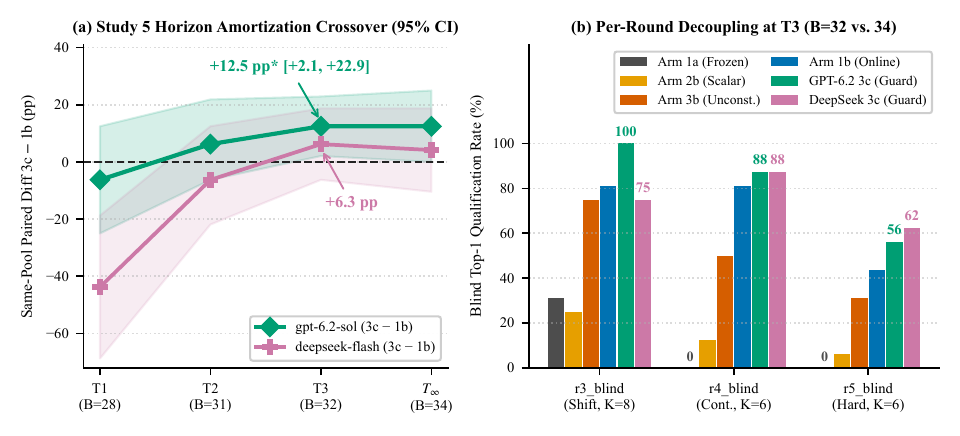}
  \caption{\textbf{Amortization horizon crossover and per-round decoupling in Study~5.} \textbf{(a)} Same-pool paired difference $\texttt{Arm 3c} - \texttt{Arm 1b}$ across $T \in \{1, 2, 3, \infty\}$ with 95\% bootstrap CI shading, eliminating cross-round difficulty confounds. At $T_1$ ($B=28$ vs.\ $34$), rewrite costs are unamortized and both models lose; by $T_3$ ($B=32$ vs.\ $34$), both cross into positive net gain (\texttt{gpt-6.2-sol}: +12.5\,pp$^*$, CI [+2.1, +22.9]\,pp). \textbf{(b)} Per-round blind Top-1 at $T_3$: frozen \texttt{Arm 1a} collapses to 0\% on $r_4/r_5$, while both guarded code hooks outperform \texttt{Arm 1b} on $r_4$ (87.5\% vs.\ 81.3\%) and hardest $r_5$ (56.3\% / 62.5\% vs.\ 43.8\%).}
  \label{fig:crossover}
\end{figure}

We run Study~5 across 16 paired chains $\times$ 3 blind rounds (48 blind episodes per arm, 14,992 fits) with both \texttt{gpt-6.2-sol} and \texttt{deepseek-flash}. All \textbf{96/96} LLM rewrites are accepted with \textbf{zero runtime errors}, \textbf{zero transport fallbacks}, and \textbf{zero semantic fallbacks}. Table~\ref{tab:e0017} and Figure~\ref{fig:crossover} present the full blind results.

\begin{table}[t]
  \centering
  \footnotesize
  \setlength{\tabcolsep}{4pt}
  \caption{\textbf{Study 5 blind results under tight sub-coverage (40.0\%) and orthogonal drift ($N=20, G=4$, 48/48 solvable).} Top: blind Top-1 rates across $T_1/T_3/T_\infty$, $T_3$ continuous margin, and invariant compliance (\texttt{m2\_v0} denotes uniform $M_2$ without Round-1 calibration). Bottom: pre-registered 16-chain paired bootstrap 95\% CIs at $T_3$ primary ($B=32$ vs.\ $34$) and $T_\infty$ ($B=34$ vs.\ $34$). Asterisks ($^*$) mark 95\% CIs strictly excluding 0.}
  \label{tab:e0017}
  \begin{tabular}{@{}lrrrrl@{}}
    \toprule
    \textbf{Policy Arm} & \textbf{\shortstack{$T_1$\\(\%)}} & \textbf{\shortstack{$T_3$\\(\%)}} & \textbf{\shortstack{$T_\infty$\\(\%)}} & \textbf{\shortstack{$T_3$ $\bar{m}_{\mathrm{pp}}$\\(P90)}} & \textbf{\shortstack{$T_3$ Stop / Breadth /\\4-Reg Cov.}} \\
    \midrule
    \texttt{Arm 1a} (Frozen $M_2$, $B=34$) & 31.25 & 10.42 & 10.42 & +12.685 (+22.37) & 0.0\% / 20.00 / 100.0\% \\
    Uniform $M_2$ (\texttt{m2\_v0}, $B=34$) & 43.75 & 22.92 & 22.92 & +10.709 (+17.74) & 0.0\% / 20.00 / 100.0\% \\
    \texttt{Arm 1b} (Online Code, $B=34$) & \textbf{81.25} & 68.75 & 68.75 & +0.487 (+4.49) & 0.0\% / 20.00 / 100.0\% \\
    \texttt{gpt-6.2-sol} Scalar (\texttt{2b}) & 25.00 & 14.58 & 12.50 & +13.186 (+21.27) & 0.0\% / 20.00 / 100.0\% \\
    \texttt{gpt-6.2-sol} Code (\texttt{3b}) & 81.25 & 52.08 & 54.17 & +2.933 (+7.61) & 33.3\% / 14.67 / 100.0\% \\
    \texttt{gpt-6.2-sol} Guarded (\texttt{3c}) & 75.00 & \textbf{81.25} & \textbf{81.25} & \textbf{+0.092} (+4.19) & \textbf{0.0\% / 20.00 / 100.0\%} \\
    \texttt{deepseek-flash} Scalar (\texttt{2b}) & 56.25 & 22.92 & 22.92 & +13.277 (+18.01) & 0.0\% / 20.00 / 100.0\% \\
    \texttt{deepseek-flash} Code (\texttt{3b}) & 37.50 & 43.75 & 41.67 & +8.377 (+19.94) & 6.3\% / 12.33 / 81.3\% \\
    \texttt{deepseek-flash} Guarded (\texttt{3c}) & 37.50 & \textbf{75.00} & \textbf{72.92} & \textbf{+0.111} (+2.81) & \textbf{0.0\% / 20.00 / 100.0\%} \\
    \bottomrule
  \end{tabular}

  \vspace{4pt}
  \scriptsize
  \setlength{\tabcolsep}{3pt}
  \begin{tabular}{@{}p{7.7cm}p{8.1cm}@{}}
    \toprule
    \multicolumn{2}{@{}l}{\textbf{Pre-Registered Paired Contrasts at $T_3$ Primary ($B=32$ vs.\ $34$, 16 chains, 10,000 resamples)}} \\
    \midrule
    $H_{\mathrm{online}}$ (\texttt{1b $-$ 1a}): \textbf{+58.33\,pp$^*$} [+47.92, +68.75] (16W/0L) &
    GPT-6.2 $H_{\mathrm{guard}}$ (\texttt{3c $-$ 3b}): \textbf{+29.17\,pp$^*$} [+16.67, +41.67] (12W/1L) \\
    GPT-6.2 \texttt{3c $-$ 1a}: \textbf{+70.83\,pp$^*$} [+62.50, +79.17] (16W/0L) &
    DeepSeek $H_{\mathrm{guard}}$ (\texttt{3c $-$ 3b}): \textbf{+31.25\,pp$^*$} [+12.50, +52.08] (9W/1L) \\
    DeepSeek \texttt{3c $-$ 1a}: \textbf{+64.58\,pp$^*$} [+54.17, +75.00] (16W/0L) &
    GPT-6.2 \texttt{3c $-$ 2b}: \textbf{+66.67\,pp$^*$} [+50.00, +81.25] (14W/0L) \\
    GPT-6.2 \texttt{3c $-$ 1b}: \textbf{+12.50\,pp$^*$} [+2.08, +22.92] (6W/1L) &
    DeepSeek \texttt{3c $-$ 2b}: \textbf{+52.08\,pp$^*$} [+37.50, +66.67] (14W/0L) \\
    DeepSeek \texttt{3c $-$ 1b}: +6.25\,pp [-6.25, +18.75] (5W/3L) &
    GPT-6.2 $T_\infty$ \texttt{3c $-$ 1b}: +12.50\,pp [0.00, +25.00] (5W/1L) \\
    \bottomrule
  \end{tabular}
\end{table}

Four empirical facts lock together with Proposition~\ref{prop:2b}:
\begin{enumerate}
  \item \textbf{Genuine $\Dstruct \gg 0$ is verified blind.} \texttt{Arm 1a} collapses to 10.42\% (0.0\% on $r_4/r_5$), while zero-LLM \texttt{Arm 1b} reaches 68.75\% (+58.33\,pp$^*$, 16/16 chain wins).
  \item \textbf{All three prerequisites are strictly necessary.} Without code expressiveness, scalar \texttt{Arm 2b} stalls at 14.58\%--22.92\%. Without host masking, unconstrained \texttt{Arm 3b} erodes breadth (14.67/20 for GPT-6.2, 12.33/20 for DeepSeek), stops early (33.3\% for GPT-6.2), or drops 4-regime coverage (81.25\% for DeepSeek), losing by -29.17\,pp$^*$ and -31.25\,pp$^*$ to \texttt{Arm 3c}. Without multi-round amortization ($T_1$, $B=28$ vs.\ $34$), both guarded models trail \texttt{Arm 1b} (-6.25\,pp and -43.75\,pp).
  \item \textbf{Decisive positive crossover by $T = 3$ (and $T \ge 2$ vs.\ frozen/scalar).} At $T_2$ ($B=31$ vs.\ $34$), \texttt{gpt-6.2-sol Arm 3c} already crosses above \texttt{Arm 1b} (87.50\% vs.\ 81.25\%, +6.25\,pp), while \texttt{deepseek-flash Arm 3c} surges past frozen/scalar baselines to 75.00\%. At primary horizon $T_3$ ($B=32$ vs.\ $34$, after paying rewrite costs), \texttt{gpt-6.2-sol Arm 3c} reaches \textbf{81.25\%} (+70.83\,pp$^*$ vs.\ \texttt{1a}, +66.67\,pp$^*$ vs.\ \texttt{2b}, +29.17\,pp$^*$ vs.\ \texttt{3b}, and a statistically significant \textbf{+12.50\,pp$^*$} [+2.08, +22.92]\,pp over strong online \texttt{Arm 1b}). \texttt{deepseek-flash Arm 3c} reaches \textbf{75.00\%} (+64.58\,pp$^*$ vs.\ \texttt{1a}, +52.08\,pp$^*$ vs.\ \texttt{2b}, +31.25\,pp$^*$ vs.\ \texttt{3b}, and +6.25\,pp vs.\ \texttt{1b}). Both guarded hooks also achieve the lowest continuous worst-case margins in the table (+0.092\,pp and +0.111\,pp vs.\ +0.487\,pp for \texttt{Arm 1b}).
  \item \textbf{Consistent per-round gains.} Decoupling by round at $T_3$ (Figure~\ref{fig:crossover}b) confirms that gains are not an artifact of one easy split: on $r_3$ (shift boundary), GPT-6.2 \texttt{3c} scores 100.0\% vs.\ 81.25\% for \texttt{Arm 1b}; on $r_4$ (continuation), both GPT-6.2 \texttt{3c} and DeepSeek \texttt{3c} score 87.50\% vs.\ 81.25\%; on $r_5$ (hardest split), both beat \texttt{Arm 1b} (56.25\% and 62.50\% vs.\ 43.75\%, with DeepSeek \texttt{3c} achieving negative mean margin -0.274\,pp).
\end{enumerate}

\section{Mechanistic Forensics: Why Guarded Hooks Beat Online Code}
\label{sec:forensics}

\begin{figure}[t]
  \centering
  \includegraphics[width=\textwidth]{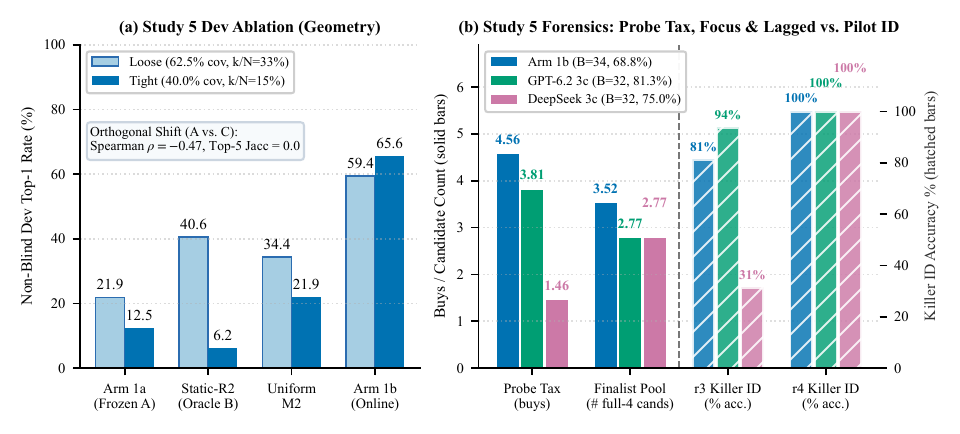}
  \caption{\textbf{Geometry lever and winning-hook forensics.} \textbf{(a)} Study~5 development ablation on identical splits: tightening budget coverage from 62.5\% ($k/N=33\%$) to 40.0\% ($k/N=15\%$) under orthogonal drift ($\rho = -0.47$, Top-5 Jaccard = 0) collapses static Round-2 tracking from 40.6\% to 6.2\% and expands \texttt{Arm 1b}'s gain over \texttt{Arm 1a} to +53.1\,pp. \textbf{(b)} Study~5 blind forensics at $T_3$: both guarded hooks lower probe tax and narrow the full-4-regime finalist pool from 3.52 to 2.77 candidates, via two distinct emergent strategies---in-round shrinkage probing (\texttt{gpt-6.2-sol}, 94\% $r_3$ ID) vs.\ cross-round lagged ultra-low-tax allocation (\texttt{deepseek-flash}, 31\% $r_3 \to$ 100\% $r_4$ ID).}
  \label{fig:forensics}
\end{figure}

How do LLM-synthesized hooks operating on $B=32$ outperform a strong hand-crafted online policy operating on $B=34$? Replaying all 48 $T_3$ blind episodes bit-for-bit exposes a clean \emph{probe-tax vs.\ confirmation-focus} mechanism (Table~\ref{tab:forensics} and Figure~\ref{fig:forensics}b).

\begin{table}[t]
  \centering
  \footnotesize
  \setlength{\tabcolsep}{3pt}
  \caption{\textbf{Mechanistic decomposition at $T_3$ (48 blind episodes, Study~5).} \texttt{Arm 1b} identifies the killer accurately (93.75\%) and reaches high finalist recall (93.75\%), but pays higher probe tax (4.56 buys) and spreads confirmation over 3.52 finalists. Both guarded LLM hooks cut probe tax and focus confirmation depth onto 2.77 finalists while preserving finalist recall.}
  \label{tab:forensics}
  \begin{tabular}{@{}p{6.6cm}rrr@{}}
    \toprule
    \textbf{Behavioral Metric ($T_3$, 48 Blind Episodes)} & \textbf{\shortstack{\texttt{Arm 1b}\\($B=34$)}} & \textbf{\shortstack{GPT-6.2 \texttt{3c}\\($B=32$)}} & \textbf{\shortstack{DeepSeek \texttt{3c}\\($B=32$)}} \\
    \midrule
    Blind Top-1 Rate / $\bar{m}_{\mathrm{pp}}$ & 68.75\% / +0.487 & \textbf{81.25\%} / \textbf{+0.092} & \textbf{75.00\%} / \textbf{+0.111} \\
    Net Probe Tax before 20/20 Screening (buys) & 4.56 & \textbf{3.81} (-0.75) & \textbf{1.46} (-3.10) \\
    Dominant Phase-1 Killer ID Accuracy (all / $r_3$ / $r_4$) & 93.8 / 81.3 / 100\% & \textbf{97.9 / 93.8 / 100\%} & 75.0 / 31.3 / 100\% \\
    Mean Finalists Reaching Full 4-Regime Coverage & 3.52 & \textbf{2.77} (focused) & \textbf{2.77} (focused) \\
    Full-4-Regime Finalist Pool Contains Qualified (\%) & 93.75\% & 93.75\% & 91.67\% \\
    \bottomrule
  \end{tabular}
\end{table}

\paragraph{Two Distinct Emergent Strategies (and Prose-vs.-Code Divergence).}
Inspecting the verbatim winning hooks on \texttt{tight\_ns\_chain\_04} (full source in Appendix~\ref{app:code}) reveals that the two model families converge on the same finalist focus (2.77 finalists) via two different algorithmic mechanisms:
\begin{itemize}
  \item \textbf{\texttt{gpt-6.2-sol}: In-Round Empirical-Bayes Shrinkage Pilot.} The hook probes all four regimes on one anchor candidate, caps the prior weight of \texttt{history\_summary} at \texttt{min(0.55, 0.15 * n\_obs)}, and deploys a second bridge candidate strictly on the highest-severity, least-observed regimes. This achieves \textbf{97.92\%} (47/48) killer identification (93.75\% on the $r_3$ shift boundary, delivering 100.0\% $r_3$ Top-1) while saving 0.75 probe buys over \texttt{Arm 1b}. It then allocates remaining confirmation buys to the top-2 full-coverage finalists via a boundary-uncertainty score $\text{uncertainty} \cdot (\text{group\_val} + \text{worst\_val} + \text{mean\_val}) / (1 + \text{rival\_gap})$.
  \item \textbf{\texttt{deepseek-flash}: Cross-Round Lagged Allocation with Ultra-Low Probe Tax.} Reading the actual code uncovers a striking \emph{prose-vs.-code divergence}: in its strategy note, \texttt{deepseek-flash} claims immediate Round-3 shift detection, yet its executable Python computes the killer score \texttt{mean + 6*fail + 0.15*std} from \texttt{last\_round\_regime\_stats} first, falling back to current-round observations only when prior means are absent. Consequently, its $r_3$ killer accuracy is only 31.25\% (75.0\% Top-1), but once $r_3$ updates \texttt{history\_summary}, $r_4/r_5$ killer accuracy jumps to 100.0\% / 93.75\% at an overall probe tax of just \textbf{1.46 buys} (1.44 on $r_4/r_5$)---3.10 buys cheaper than \texttt{Arm 1b}. Funneling those saved buys into top-2 finalist confirmation lets \texttt{deepseek-flash} beat \texttt{Arm 1b} overall (75.0\% vs.\ 68.75\%) and achieve the highest score on the hardest $r_5$ split (62.50\% vs.\ 43.75\%).
\end{itemize}

This finding carries a broader lesson: under tight sub-coverage budgets, paying a high per-round probe tax to guarantee near-perfect regime identification can be suboptimal once confirmation depth becomes the binding bottleneck.

\section{Practical Design Rules, Limitations, and Conclusion}
\label{sec:conclusion}

\paragraph{Three Actionable Rules for Practitioners.}
Our phase diagram translates directly into engineering practice for budget-constrained agent evaluation loops:
\begin{enumerate}
  \item \textbf{Build structured $M_2$ scheduling first.} Replacing flat screening with three-phase shortlist confirmation delivers +12.5 to +29.2\,pp at zero LLM cost.
  \item \textbf{Never allow unconstrained LLM rewriting of evaluation control flow.} Across stationary, loose non-stationary, and tight orthogonal drift, free-form code erodes screening breadth, multi-regime coverage, and budget exhaustion, costing -12.5 to -27.1\,pp even with zero runtime errors. Always enforce the combinatorial feasibility mask $L(s)$ in the host engine.
  \item \textbf{Deploy guarded code rewriting only when all three phase conditions hold.} When distributions are stationary or coverage is loose ($\ge 60\%$), use deterministic $M_2$ or lightweight online rules. Activate host-guarded code hooks only under tight sub-coverage ($\le 45\%$), orthogonal cross-round regime drift ($\Dstruct \gg 0$), and multi-round deployment ($T \ge 2$).
\end{enumerate}

\paragraph{Limitations and Reproducibility.}
Four boundaries qualify our conclusions. First, our claims apply to low-budget, short-horizon ($T \le 3$) evaluation-policy rewriting, not multi-generation open-ended codebase evolution \citep{zhang2025dgm,wang2025hgm}. Second, the tight-coverage orthogonal crossover (Study~5) is validated on real California Housing tabular shift; extending it to a second physical domain with orthogonal PDE shifts is left to future work. Third, cross-backend wall-time and token comparisons between \texttt{gpt-6.2-sol} (API, median 23--94\,s) and \texttt{deepseek-flash} (HTTPS API, median 55--75\,s) are descriptive rather than hardware-normalized. Fourth, Study~3 incurred 2/16 GPT-6.2 transport fallbacks (verified non-confounding via 14/16 sensitivity in Appendix~\ref{app:sensitivity}; eliminated to 0/48 in Studies~4 and~5). To support exact verification despite commercial LLM stochasticity, our release follows a two-tier reproducibility protocol: (i) \emph{offline bit-exact replay} from frozen LLM policy artifacts to reproduce every table, CI, and figure with zero API calls, and (ii) \emph{online statistical replication} with full prompts, sandbox code, and model snapshots.

\paragraph{Conclusion.}
Evaluation-policy self-rewriting is neither a universal win nor a dead end. Its payoff follows a sharp two-sided phase boundary governed by scheduling structure, finite-sample meta-overfitting, structural-prior erosion, and amortization horizon. Locking combinatorial coverage invariants into the host engine removes the erosion barrier; once structural drift is severe and budgets are tight, guarded LLM code hooks cross cleanly into positive net gain and surpass even strong hand-crafted online allocators.


\newpage
\appendix

\section{Proofs of Theoretical Results}
\label{app:proofs}

\begin{proof}[Proof Sketch of Proposition~\ref{prop:1a}]
Under $B < NG$, at most $\lfloor B/G \rfloor < N$ candidates can receive observations on all $G$ regimes. Any uniform flat allocation that distributes queries across regimes without shortlisting leaves a non-empty subset $\mathcal{U} \subseteq \mathcal{C}$ of size $|\mathcal{U}| \ge N - \lfloor B/G \rfloor$ unverified on at least one regime. If an unqualified specialist $c \in \mathcal{U}$ scores well on observed regimes while failing the unobserved bottleneck $g^\star$, its empirical worst margin underestimates $\mpp(c) > 0$, yielding a strictly positive misselection floor proportional to the unscreened specialist density.
\end{proof}

\begin{proof}[Proof Sketch of Theorem~\ref{thm:1b}]
Let $\mathcal{E}_{\mathrm{screen}}$ be the event that the shortlist $\mathcal{S}$ ($|\mathcal{S}|=k$) contains no qualified candidate, with $\mathbb{P}(\mathcal{E}_{\mathrm{screen}}) = \varepsilon_{\mathrm{screen}}$, and let $\mathcal{E}_{\mathrm{other}}$ be the event that a non-bottleneck regime misestimation flips delivery ($\mathbb{P}(\mathcal{E}_{\mathrm{other}}) \le \varepsilon_{\mathrm{other}}$). Conditioned on $\mathcal{E}_{\mathrm{screen}}^c \cap \mathcal{E}_{\mathrm{other}}^c$, delivery fails only if at least one of the $q \le k$ uncertain shortlisted candidates $c \in \mathcal{S}$ has its sample bottleneck mean $\hat{\mu}_{g^\star}^{(m)}(c)$ cross $\tau_{\mathrm{grp}}$, which requires $|\hat{\mu}_{g^\star}^{(m)}(c) - \mu_{g^\star}(c)| \ge \Delta$. Because $\hat{\mu}_{g^\star}^{(m)}(c) - \mu_{g^\star}(c)$ is the average of $m$ independent $\sigma$-sub-Gaussian errors, it is $(\sigma/\sqrt{m})$-sub-Gaussian; by Chernoff--Hoeffding's inequality and a union bound over the $q$ uncertain candidates, this bad event has probability at most $2q\exp(-m\Delta^2 / (2\sigma^2))$. Combining the three events via a union bound yields \eqref{eq:thm1b}.
\end{proof}

\begin{proof}[Proof Sketch of Theorem~\ref{thm:2a} and Proposition~\ref{prop:2b}]
For any finite policy class $\Pi$, Hoeffding's inequality plus a union bound over $\pi \in \Pi$ implies that with probability at least $1-\alpha$, $\sup_{\pi \in \Pi} |\hat{U}_n(\pi) - U(\pi)| \le c_0 \sqrt{\log(2|\Pi|/\alpha)/(2n)}$. Hence the empirically selected $\hat{\pi} \in \arg\max_{\pi \in \Pi} \hat{U}_n(\pi)$ satisfies $U(\hat{\pi}; B_0) \le \sup_{\pi \in \Pi} U(\pi; B_0) = U(\pi_{\mathrm{det}}; B_0) + \Dstruct$ with finite-sample meta-regret $R_{\mathrm{meta}}(|\Pi|, n) = \mathbb{E}[\sup_{\pi \in \Pi} U(\pi) - U(\hat{\pi})] \ge 0$ (strictly positive when $|\Pi|$ contains suboptimal policies competing with $\pi_{\mathrm{det}}$ under noise). Deducting the amortized rewrite cost $\lambda \Crw / T$ and any invariant-erosion penalty $\Derosion$ incurred by unconstrained code synthesis yields \eqref{eq:thm2a}--\eqref{eq:cor2c}.
\end{proof}

\begin{proof}[Proof of Lemma~\ref{lem:mask}]
At initial state $s_0$ with $b_{\mathrm{rem}} = B \ge N + G - 1$, $U(s_0) = N$ and $\min_{i} (G - 0 - 1) = G - 1$, so $L(s_0) = N + G - 1 \le B$. Suppose by induction that at state $s$ with remaining budget $b_{\mathrm{rem}} \ge 1$, $L(s) \le b_{\mathrm{rem}}$. Let $i^\star \in \arg\min_{i \in E(s)} (G - r_i(s) - \mathbf{1}[r_i(s)=0])$. If $r_{i^\star}(s) < G$, querying an unobserved regime of $i^\star$ reduces $L$ by $1$ (if $r_{i^\star}(s) = 0$, $U$ drops by $1$ while the min term is unchanged; if $r_{i^\star}(s) \ge 1$, $U$ is unchanged while $G - r_{i^\star}$ drops by $1$). If $r_{i^\star}(s) = G$ and $U(s) > 0$, querying any unseen candidate reduces $U$ by $1$. Thus $\mathcal{A}_{\mathrm{feas}}(s)$ is always non-empty whenever $L(s) = b_{\mathrm{rem}} > 0$, and every feasible action preserves $L(s') \le b_{\mathrm{rem}} - 1$. At termination ($b_{\mathrm{rem}} = 0$), $0 \le L(s_{\mathrm{end}}) \le 0$ forces $U(s_{\mathrm{end}}) = 0$ (all $N$ candidates screened) and $\min_{i \in E(s_{\mathrm{end}})} (G - r_i(s_{\mathrm{end}})) = 0$ (at least one candidate has full $G$-regime coverage).
\end{proof}

\section{Sensitivity Analyses and Margin Reporting Clarifications}
\label{app:sensitivity}

\paragraph{Study 3 (14/16 Non-Fallback Chains).}
In Study~3 non-stationary runs, 2/16 \texttt{gpt-6.2-sol} chains (\texttt{nonstationary\_chain\_14}, \texttt{15}) triggered transport fallbacks to \texttt{v0\_m2} (which scored 100\% on those two chains). Recomputing strictly on the 14/16 pure non-fallback chains confirms the fallbacks did not hurt GPT-6.2: at $T_3$, GPT-6.2 Code \texttt{3b} scores 90.48\% vs.\ 100.0\% for \texttt{Arm 1a} (-9.52\,pp, 95\% CI [-16.67, -2.38]\,pp), 97.62\% for \texttt{Arm 1b} (-7.14\,pp, CI [-16.67, +2.38]\,pp), and 95.24\% for GPT-6.2 Scalar \texttt{2b} (-4.76\,pp, CI [-16.67, +7.14]\,pp).

\paragraph{Study 4 ($n=14$ Pure-Code Subset and Max-Margin Aggregation).}
In Study~4, 2/48 \texttt{deepseek-flash} \texttt{Arm 3c} calls hit the schema \texttt{maxLength} limit and fell back to \texttt{v0\_m2}. Excluding those two chains ($n=14$) yields nearly identical results: $T_3$ \texttt{3c} = 69.05\% vs.\ \texttt{3b} = 54.76\% (+14.29\,pp); $T_\infty$ \texttt{3c} = 71.43\% vs.\ \texttt{3b} = 54.76\% (+16.67\,pp). In Table~\ref{tab:e0015}, chain-level $\max \mpp$ (+29.47\,pp for \texttt{Arm 1a}) denotes the maximum over 16 chain-averaged margins (averaging $r_3, r_4, r_5$), whereas raw single-pool worst margins on the three unsolvable $r_4$ pools reach +49.6\,pp to +98.0\,pp for \texttt{Arm 1a}.

\section{Blind-Isolation Audit, Permutation Invariance, and Compute Ledger}
\label{app:audit}

Every formal blind study enforced cryptographic delivery sealing before holdout unsealing (\texttt{frozen\_at} $<$ \texttt{unsealed\_at} $\le$ \texttt{first\_blind\_access\_at}) with zero blind accesses during search:
\begin{itemize}
  \item \textbf{Study 1 (PDE):} 7,056 solves (211,680 forward/adjoint pairs), 48 \texttt{gpt-6.2-sol} calls (0 fallbacks), 144/144 permutation-invariance byte checks passed, \texttt{freeze\_to\_unseal} = +3,518\,ms, \texttt{unseal\_to\_first\_blind} = +12\,ms.
  \item \textbf{Study 2 (ML Stationary):} 10,656 fits, 120 LLM calls (48 GPT-6.2 + 72 DeepSeek, 1 transient network fallback on DeepSeek conservative), 144/144 permutation checks passed, \texttt{freeze\_to\_unseal} = +1,385\,ms, \texttt{unseal\_to\_first\_blind} = +20\,ms.
  \item \textbf{Study 3 (ML $2\times 2\times 5$R):} 28,440 fits, 199 LLM calls (131 DeepSeek + 68 GPT-6.2), 0 code runtime failures, 192/192 permutation checks passed, \texttt{freeze\_to\_unseal} = +1,338\,ms, \texttt{unseal\_to\_first\_blind} = +9\,ms.
  \item \textbf{Study 4 (Hard-NS + Guard):} 14,220 fits, 103 LLM calls (49 GPT-6.2 + 54 DeepSeek), 0 runtime failures, 0 transport fallbacks, 2 schema-limit fallbacks, \texttt{freeze\_to\_unseal} = +1,462\,ms, \texttt{unseal\_to\_first\_blind} = +11\,ms.
  \item \textbf{Study 5 (Tight Orthogonal NS):} 14,992 fits, 101 LLM calls (49 GPT-6.2 + 52 DeepSeek, 96/96 pure accepted), 0 runtime failures, 0 transport/semantic fallbacks, \texttt{freeze\_to\_unseal} = +1,405\,ms, \texttt{unseal\_to\_first\_blind} = +10\,ms.
\end{itemize}

\clearpage
\section{Representative Winning \texttt{Arm 3c} Synthesized Code Excerpts}
\label{app:code}

Below are the core decision excerpts from the verbatim \texttt{Arm 3c} hooks on \texttt{tight\_ns\_chain\_04} (Study~5, where both models achieved 3/3 independent blind round qualifications across $r_3\text{--}r_5$, vs.\ 1/3 for \texttt{Arm 1b}).

\noindent\textbf{\texttt{gpt-6.2-sol} (Empirical-Bayes Shrinkage Pilot + Boundary-Uncertainty Focus):}\par\smallskip
\begin{lstlisting}
# Cap prior weight of history_summary at <= 0.55 observations
weight = min(0.55, 0.15 * (stats.get('n_obs') or 0))
severity[regime] = (weight * prior + sum(evidence)) / max(0.01, weight + len(evidence))
killer = max(regimes, key=severity.get)

# Focus remaining confirmation buys on top-2 full-coverage finalists
for cand in full[:2]:
    rival_gap = max(0.0, worst - ranks[best][1])
    for regime in regimes:
        uncertainty = max(noise[regime], 0.5 * width) / pow(len(values), 0.65)
        group_value = 1.0 / (1.0 + abs(margin) / uncertainty)
        worst_value = 1.0 / (1.0 + max(0.0, worst - margin) / uncertainty)
        mean_value  = 0.45 / (1.0 + abs(mean - overall) / uncertainty)
        cell_score  = uncertainty * (group_value + worst_value + mean_value)
        priority[cell] = cell_score / (1.0 + rival_gap)
\end{lstlisting}

\noindent\textbf{\texttt{deepseek-flash} (Cross-Round Lagged Killer + Ultra-Low Probe Tax):}\par\smallskip
\begin{lstlisting}
# Reads last_round_regime_stats first (lagged on r3, ultra-low 1.44-buy tax on r4/r5)
for r in regimes:
    st = lr.get(r, {})
    mean = st.get('mean_loss_pp')
    fail = st.get('failure_rate', 0.0)
    std  = st.get('std_loss_pp', 0.0)
    if not isinstance(mean, (int, float)):  # fallback to current obs only if missing
        vals = [v for k, arr in losses.items() if k[1] == str(r) for v in arr]
        mean = sum(vals) / len(vals) if vals else 0.0
    score = float(mean) + 6.0 * float(fail) + 0.15 * float(std)
    if killer is None or score > bestscore:
        bestscore, killer = score, r
\end{lstlisting}

\end{document}